\documentclass{article}

\usepackage[numbers]{natbib}
\usepackage{enumitem}
\usepackage{amsmath}

\usepackage[main, final]{neurips_2026}

\usepackage[utf8]{inputenc} 
\usepackage[T1]{fontenc}    
\usepackage{hyperref}       
\usepackage{url}            
\usepackage{booktabs}       
\usepackage{amsfonts}       
\usepackage{nicefrac}       
\usepackage{microtype}      
\usepackage{xcolor}         

\usepackage{overpic}

\usepackage{graphicx}
\usepackage{amsmath}
\usepackage{amssymb}
\usepackage{multirow}
\usepackage{caption}
\usepackage{makecell}
\usepackage{bbding} 
\usepackage{lipsum}
\usepackage{bm}
\usepackage[american]{babel}
\usepackage{array}

\usepackage{float}
\usepackage{subfig}

\usepackage{tabularx}
\usepackage{adjustbox}
\usepackage{wrapfig}
\usepackage{pifont}

\RequirePackage{xspace}

\makeatletter
\DeclareRobustCommand\onedot{\futurelet\@let@token\@onedot}
\def\@onedot{\ifx\@let@token.\else.\null\fi\xspace}

\def\eg{\emph{e.g}\onedot} 
\def\ie{\emph{i.e}\onedot}

\makeatother

\usepackage[capitalize]{cleveref}
\crefname{section}{Sec.}{Secs.}
\Crefname{section}{Section}{Sections}
\Crefname{table}{Table}{Tables}
\crefname{table}{Tab.}{Tabs.}
\Crefname{equation}{Equation}{Equations}
\crefname{equation}{Eqn.}{Eqns.}

\title{SAX: Advancing Video Diffusion Models for Sequential Action Execution}

\author{
  \textbf{Haoyu~Wang$^{1}$,\quad Baorui Ma$^{2}$,\quad Donglin Di$^{2}$,\quad Shiliang Zhang$^{1,}$\thanks{Corresponding authors.}} \\
  $^1$ State Key Laboratory of Multimedia Information Processing, \\School of Computer Science, Peking University\\ \quad $^2$Li Auto \\
  \texttt{\small haoyu.wang@stu.pku.edu.cn, mabaorui2014@gmail.com,} \\ 
  \texttt{\small donglin.ddl@gmail.com, slzhang.jdl@pku.edu.cn} \\
}

\begin{document}

\maketitle

\begin{abstract}
Video diffusion models have recently achieved remarkable visual fidelity. However, when handling complex instructions with multi-action sequential prompts, existing models frequently suffer from severe action omission or state freezing. We attribute this bottleneck to two fundamental flaws: i) semantic entanglement, where appearance and motion concepts are heavily intertwined within the text embedding space; and ii) temporal attention leakage, wherein the global nature of cross-attention along the temporal dimension biases the model towards the most visually salient action tokens throughout the entire video. 
To break this bottleneck, we propose SAX, a novel diffusion transformer framework designed for the synergistic generation of appearance and dynamic actions. First, we introduce a dual-stream attention mechanism that explicitly decouples dynamic action interactions from the static appearance generation process. Besides, to establish a precise temporal-action mapping, we design the Layer-adaptive Action Choreographer. By integrating a shared Global Temporal Table and an Action Ordinal Table, this module dynamically generates a temporal-action alignment map for each layer. Furthermore, to overcome the implicit convergence difficulties inherent in temporal-action alignment optimization, we innovatively employ a Vision-Language Model as a temporal-semantic supervisor. Through distribution distillation, we directly inject the VLM's powerful temporal-action grounding priors into the learning of the alignment maps. Extensive experiments on action generation and prediction demonstrate that SAX substantially outperforms existing models across core metrics.
\end{abstract}

\section{Introduction}
\label{sec:intro}

\begin{figure*}[t]
\centering
    \includegraphics[width=\textwidth]{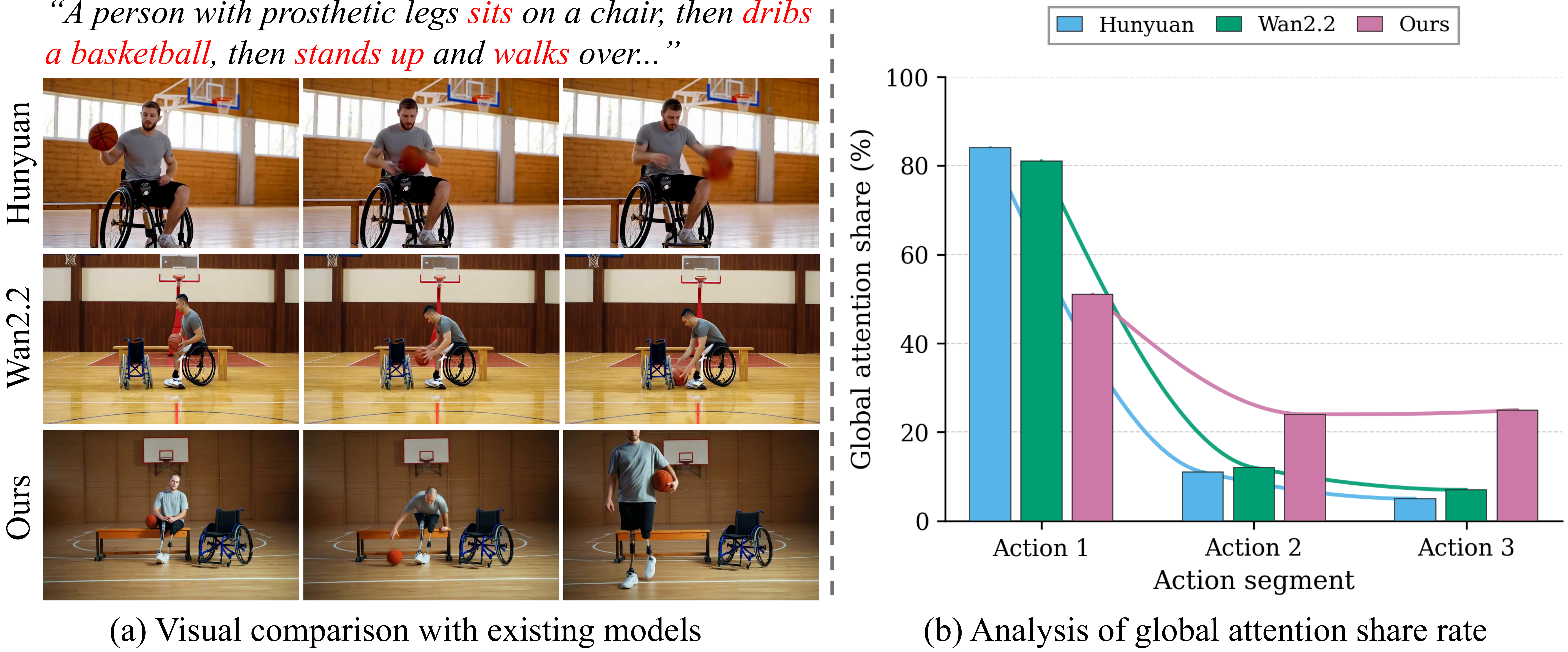}
    \caption{(a) Visual results of existing video diffusion models in multi-action execution scenarios. (b) Statistical attention distribution across different models, revealing a systematic bias where the primary action hoards the vast majority of cross-attention capacity, suppressing subsequent dynamics.}
    \label{fig:motivation}
\end{figure*}

Video generation and prediction based on diffusion models~\cite{hong2022cogvideo, yang2024cogvideox, kong2024hunyuanvideo, wan2025wan, video-as-answer, video-gpt, liu2026linca} has recently garnered substantial research interest due to its broad application potentials and unprecedented achievements in visual fidelity. However, a core challenge lies in accurately executing complex user instructions, particularly for multi-action sequential prompts, \eg "A person with prosthetic legs sits on a chair, then dribs a basketball, then stands up and walks over", 
while preserving the appearance consistency of the generated videos. While existing models excel at depicting static scenes or single short-term motions, they frequently struggle to maintain temporal and semantic coherence across multiple sequential actions~\cite{chefer2025videojam}, often suffering from severe action omission or state freezing during the dynamic generation process, as shown in~\cref{fig:motivation}(a).

To understand the root causes of these failures, we delve into the internal mechanisms of current Diffusion Transformers (DiTs)~\cite{dit}, and attribute this temporal-semantic degradation primarily to two fundamental bottlenecks. 
First, semantic entanglement arises within the text feature space. State-of-the-art text encoders~\cite{T5, clip} compress both static appearance attributes (\eg "prosthetic legs") and dynamic motion concepts (\eg "sits", "walks") into a shared, entangled embedding space. During the text-to-video interaction, the inherently more stable appearance features tend to dominate the representation, thereby severely diluting the dynamic semantics required to drive sequential actions. 
More critically, existing architectures suffer from temporal attention leakage within the standard cross-attention mechanism~\cite{sd, svd, zhang2023self}. By default, the visual tokens of every generated frame globally query the entire text prompt. Devoid of explicit temporal constraints, this unconstrained routing inevitably triggers an attention collapse phenomenon: all frames across the timeline disproportionately fixate on the most visually salient action tokens.
To quantitatively validate this hypothesis, we conduct a probing experiment with fifty multi-action prompts on existing models including  HunyuanVideo~\cite{kong2024hunyuanvideo}, and Wan2.2~\cite{wan2025wan}. As illustrated in Figure~\ref{fig:motivation}(b), the temporal cross-attention map of current models exhibits severe leakage: across all generated frames, the model disproportionately fixates on the most visually salient action token (\eg Action 1), maintaining a persistently high attention weight throughout the video. In contrast, subsequent actions receive suppressed. 
Consequently, the temporal progression of the model is effectively paralyzed, hindering its ability to transition to subsequent motions prescribed by the prompt.

Motivated by these critical observations, we present SAX, a novel synergistic DiT framework designed to break this temporal-semantic bottleneck. Our core philosophy is to preserve the exceptional appearance-rendering capabilities of the foundational video model while equipping it with an effective action generation engine. Specifically, SAX achieves this through two pivotal architectural interventions. 
First, we propose the dual-stream appearance-semantic decoupling~\cite{wang2025mosa, zhao2026comovi}. To prevent motion semantics from being overshadowed by appearance features, we introduce a parallel action attention within each Transformer block. While the original cross-attention mechanism focuses exclusively on static appearance prompts, the parsed dynamic action instructions are routed through this dedicated pathway. This explicit isolation ensures no interference between static and dynamic features before their synergistic fusion. 
Moreover,  we introduce the explicit temporal-action alignment within action attention to alleviate temporal attention leakage. We abandon the unreliable paradigm of letting the model blindly infer temporal correspondences. Instead, we propose a Layer-adaptive Action Choreographer. By integrating the output from  the shared Global Temporal Table and an Action Ordinal Table, the lightweight network dynamically predicts a temporal-action alignment map at each layer. By directly injecting this temporal-action alignment map as a deterministic prior into the attention logits, we enforce a strict temporal constraint, \ie visual tokens at a specific video frame are compelled to attend only to their chronologically corresponding action tokens.

While the proposed architectural design provides a rigorous structural constraint, optimizing this dynamic temporal-action alignment map from scratch remains a formidable challenge. Existing work~\cite{chefer2025videojam} shows that relying solely on the vanilla reconstruction-based diffusion objective often leads to an overemphasis on appearance fidelity, where the precise time-to-action correspondences are never fully realized. 
To elegantly bypass this optimization bottleneck, we leverage the pre-trained knowledge of large-scale Video-Language Models (VLMs)~\cite{qwen3vl}. Having been comprehensively trained on massive text-video datasets, these VLMs naturally encapsulate profound temporal grounding capabilities; their internal attention matrices intrinsically encode fine-grained knowledge of exactly which action unfolds at which specific second. Capitalizing on this insight, we introduce an innovative Temporal-Action Alignment Distillation paradigm. Specifically, we repurpose a frozen VLM as a temporal-semantic supervisor, extracting its precise attention distributions to serve as soft-label ground truths. By optimizing the Kullback-Leibler (KL) divergence, we directly distill these rich localization priors into our Layer-adaptive Action Choreographer. This strategic knowledge transfer elegantly resolves the ambiguity of unguided temporal-action alignment, resulting in highly efficient training convergence and exceptionally precise multi-action execution.

In summary, our key contributions lie in three aspects:
i) We propose SAX, a novel Diffusion Transformer framework tailored for complex multi-action video generation and prediction. By systematically integrating a dual-stream decoupling mechanism and a Layer-adaptive Action Choreographer, SAX alleviate temporal attention leakage and achieves explicit alignment between sequential instructions and visual motions.
ii) We introduce a effective Temporal-Action Alignment Distillation paradigm. By leveraging a frozen VLM as a temporal-semantic supervisor, we distill its precise cross-modal attention priors into our network. This strategy elegantly overcomes the implicit convergence bottlenecks traditionally associated with optimizing dynamic Temporal-Action alignment maps from scratch.
iii) Extensive experiments across challenging multi-action video generation and prediction tasks demonstrate the superiority of our approach.

\section{Related Work}

\subsection{Video Generation}
Early diffusion-based video generation models~\cite{svd, wang2023modelscope, chen2024videocrafter2, xing2025dynamicrafter, wang2024lavie, qin2026avits} predominantly rely on UNet architectures, which typically inflate pre-trained 2D image diffusion models~\cite{sd, wang2025mv} by inserting temporal attention or 3D convolutions to capture motion dynamics. For instance, Stable Video Diffusion (SVD)~\cite{svd} and VideoCrafter introduce robust temporal layers and spatial-temporal cross-attention mechanisms to enable high-fidelity video synthesis and robust text-to-video generation. These UNet-based approaches established a strong foundation for generating visually coherent short video clips by learning temporal priors from large-scale video datasets.
Recently, the paradigm has significantly shifted towards Diffusion Transformer (DiT) architectures~\cite{dit, gan2025humandit, sun2025cosh}, which exhibit superior scalability and a stronger capacity for processing complex spatio-temporal tokens. Building upon this foundation, models such as CogVideoX~\cite{hong2022cogvideo, yang2024cogvideox} employ 3D causal VAEs~\cite{vae} and expert transformer blocks to enhance text-video alignment and motion smoothness. Furthermore, DiT-based models like HunyuanVideo~\cite{kong2024hunyuanvideo} and Wan~\cite{wan2025wan} have pushed the boundaries of resolution, duration, and visual quality by leveraging large-scale unified spatio-temporal attention mechanisms and refined latent space representations.

However, despite achieving remarkable visual fidelity, the aforementioned methods frequently struggle when processing complex instructions that contain multi-action sequence prompts. Specifically, they often suffer from severe action omission or state freezing during generation. 
To address these challenges, we propose a novel diffusion transformer framework designed to synergistically generate appearance and dynamic motion. By introducing a dual-stream attention mechanism to explicitly decouple dynamic action interactions from static appearance generation, alongside a layer-adaptive action orchestrator and VLM-distilled temporal semantic supervision, our method establishes precise temporal-action mappings and overcomes the multi-action generation bottleneck of existing models.

\subsection{Video Prediction}

Beyond standard text-to-video synthesis, forecasting future video states given an initial visual context, often referred to as video prediction~\cite{hoppe2022diffusion, gao2022simvp, video-as-answer, video-gpt, omni-video, xu2025egoexo, zhang2024anycost, xing2025aid}, has emerged as a crucial frontier for developing comprehensive physical world models. Recent advancements have begun integrating autoregressive paradigms with diffusion processes to tackle this challenge. For instance, Video-GPT~\cite{video-gpt} introduces a next clip diffusion framework that treats video clips as a new form of visual language. By autoregressively denoising future clips conditioned on clean historical frames, it effectively bridges language modeling principles with continuous video generation, demonstrating strong capabilities in long-term prediction and physical world simulation. Furthermore, the scope of video prediction has expanded from raw frame continuation to instruction-driven visual reasoning. This shift is exemplified by the video-next-event prediction paradigm~\cite{xing2025aid, video-as-answer}, which demands dynamic video responses to procedural or predictive queries rather than simple text answers. To achieve this, recent methods such as the Video-as-Answer~\cite{video-as-answer} framework employ a joint reinforcement learning strategy to orchestrate a vision-language model and a video diffusion model as a unified system. By co-optimizing these models via shared rewards, it ensures that the predicted future events are logically deduced from the multimodal context and rendered with high visual and semantic consistency.

However, because these video prediction models either utilize existing video generation models as their foundational backbone~\cite{video-as-answer, xing2025aid} or adopt highly similar model architectures and training paradigms~\cite{omni-video, gao2022simvp}, they inevitably inherit the same limitations. Consequently, when tasked with predicting complex dynamic actions or executing multi-step visual reasoning, they frequently suffer from identical issues of severe action omission and state freezing. This shared bottleneck across both video generation and prediction tasks underscores the critical need for a more dedicated framework capable of explicitly disentangling and aligning complex spatio-temporal dynamics.

\begin{figure*}[t]
\centering
    \includegraphics[width=\textwidth]{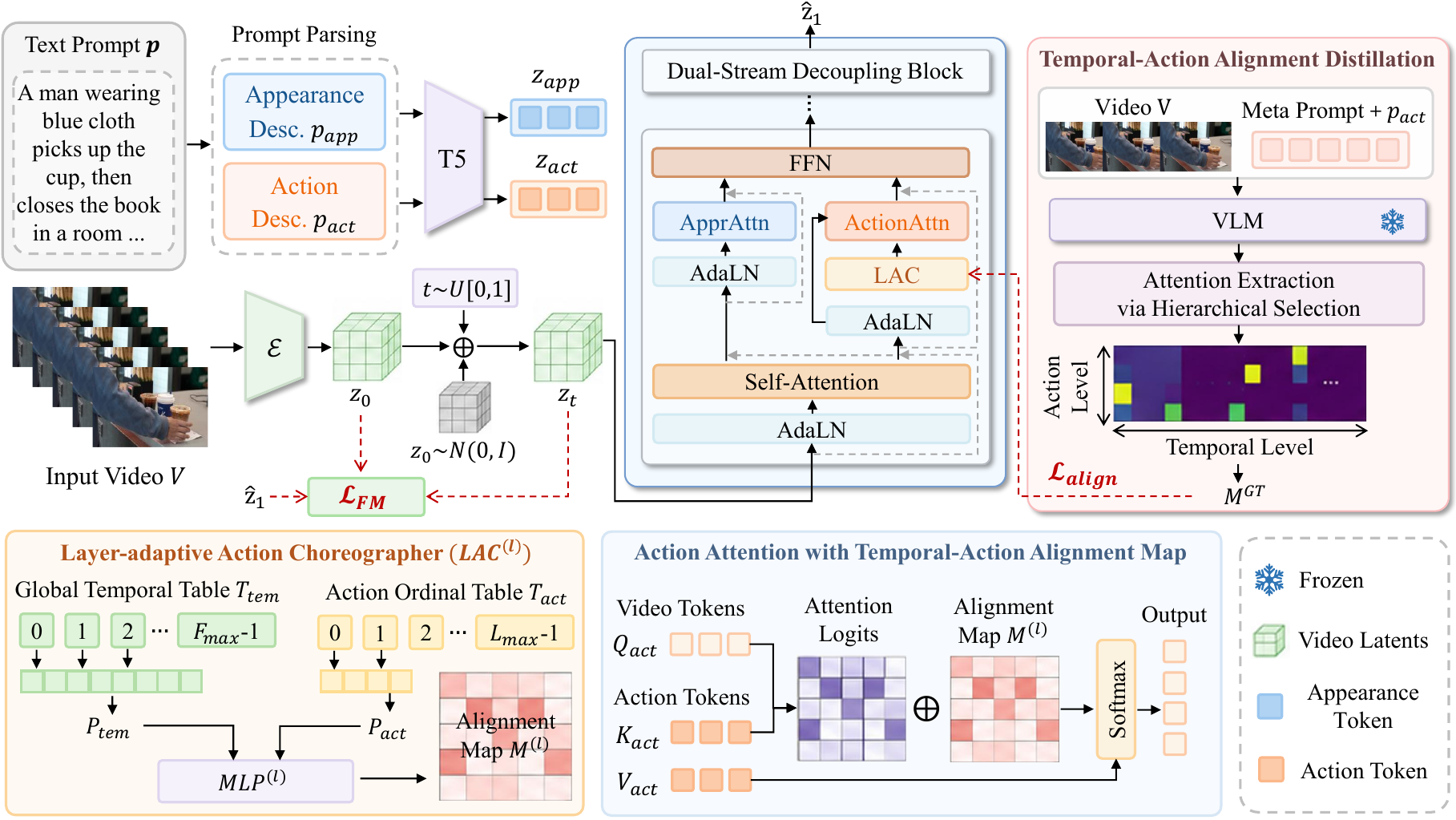}
    \caption{Overview of the proposed method, which employ a diffusion transformer framework for jointly modeling appearance and dynamic motion in complex video generation and prediction.}
    \label{fig:framework}
\end{figure*}

\section{Methodology}
\label{sec:method}

In this section, we present the proposed SAX, a novel Diffusion Transformer (DiT) framework tailored for multi-action video generation, as shown in~\cref{fig:framework}. We first formulate the background of DiT-based video generation and provide an overview of our framework (Sec.~\ref{subsec:formulation}). Subsequently, we detail the Layer-adaptive Action Choreographer for explicit temporal-action alignment (Sec.~\ref{subsec:alignment}), followed by the Temporal-Action Alignment Distillation paradigm via a Vision-Language Model (VLM) supervisor (Sec.~\ref{subsec:distillation}).

\subsection{Overview}
\label{subsec:formulation}

\paragraph{Preliminaries on Video Generation.}
The remarkable empirical success and intrinsic scalability of Diffusion Transformers~\cite{dit} have positioned them at the forefront of contemporary video generation research. Aligning with established methodologies~\cite{yang2024cogvideox, wan2025wan, kong2024hunyuanvideo}, we employ a DiT framework as our core generative engine, systematically extending its architecture to facilitate the precise execution of multi-action sequences.

Formally, a training instance comprises a textual prompt $p$ and an associated video sequence $V$. We utilize a pre-trained T5 text encoder~\cite{T5} to derive the contextualized embeddings $z_{p} \in \mathbb{R}^{B \times L \times D}$, where $B, L,$ and $D$ define the batch size, sequence length, and embedding dimensionality, respectively. Concurrently, the visual input $V$ is projected into a lower-dimensional manifold via a VAE encoder $\mathcal{E}$, yielding the pristine data latent $z_1 \in \mathbb{R}^{B \times F \times C \times H \times W}$, distributed across temporal ($F$), channel ($C$), and spatial ($H, W$) axes. Under the continuous-time flow matching paradigm, we construct a probability flow connecting a tractable prior distribution, typically standard Gaussian noise $z_0 \sim \mathcal{N}(0, \mathbf{I})$, to the target data distribution $z_1$. Specifically, we define a linear interpolation schedule to formulate the intermediate state at continuous time $t \in [0, 1]$ as $z_t = t z_1 + (1 - t) z_0$. Taking both the conditioning signal $z_{p}$ and the intermediate latent $z_t$ as inputs, the network $\mathcal{M}_\theta$ is optimized to estimate the velocity vector field governing this transformation. The training objective focuses on matching the predicted velocity with the ground-truth trajectory derivative $z_1 - z_0$, formally defined as:
\begin{equation}
\mathcal{L}_{FM} = \mathbb{E}_{z_0, z_1, p, t} \left\| \mathcal{M}_{\theta}(z_t, z_{p}, t) - (z_1 - z_0) \right\|^2_2,
\label{eq:L_fm}
\end{equation}
where $t \sim \mathcal{U}[0, 1]$ is a uniformly sampled time step. During inference, we sample an initial noise tensor $z_0 \sim \mathcal{N}(0, \mathbf{I})$ and simulate the empirical probability flow ordinary differential equation (ODE) from $t=0$ to $t=1$ using numerical ODE solvers, continuously conditioned on the text embeddings $z_{p}$. The resulting integrated latent $z_1$ is subsequently mapped back to the pixel space by the VAE decoder $\mathcal{D}$ to generate the final output video $V^{'}$.

\paragraph{Overview of the SAX Framework.}
In vanilla cross-attention mechanisms, visual tokens across all frames globally query the unified text embedding $z_{p}$, which inevitably leads to semantic entanglement and temporal attention leakage. To address this, we parse the prompt $p$ into a static appearance description $p_{app}$ and a sequence of dynamic action instructions $p_{act} = \{a_1, a_2, \dots, a_N\}$, yielding respective embeddings $z_{app}$ and $z_{act}$. 

Building upon the vanilla DiT block, we propose a dual-stream appearance-semantic decoupling architecture. To prevent action semantics from being overshadowed by appearance features, we introduce a parallel action attention module within each Transformer block. While the original cross-attention mechanism focuses exclusively on the static appearance prompt $z_{app}$, the parsed dynamic action instructions $z_{act}$ are routed through this dedicated pathway. This explicit isolation ensures no interference between static and dynamic features prior to their synergistic fusion. Formally, for the $l$-th DiT block, the hidden video states $h^{(l)}$ are updated as:
\begin{equation}
h^{(l)}_{out} = \text{FFN} \left( h^{(l)} + \text{ApprAttn}(h^{(l)}, z_{app}) + \text{ActionAttn}(h^{(l)}, z_{act}, M^{(l)}) \right),
\label{eq:dual_stream}
\end{equation}
where ApprAttn represents the appearance attention module, ApprAttn represents the action attention module, and
$M^{(l)} \in \mathbb{R}^{(F \times H \times W) \times N}$ serves as a deterministic temporal-action alignment map specifically tailored for the $l$-th layer.

To construct $M^{(l)}$, we design the Layer-adaptive Action Choreographer (LAC). By integrating the temporal embeddings $P_{tem}$ from a shared Global Temporal Table  (representing frame indices) and the action embeddings $P_{act}$ from a shared Action Ordinal Table  (representing the sequential order of actions), a lightweight network dynamically predicts the alignment map.
This map acts as a spatial-temporal bias injected into the attention logits of the $\text{ActionAttn}$ module, mathematically compelling specific visual frames to attend only to their chronologically corresponding action tokens. 

Finally, since optimizing the dynamic alignment map $M^{(l)}$ from scratch solely via $\mathcal{L}_{FM}$ leads to implicit convergence difficulties, we introduce the Temporal-Action Alignment Distillation paradigm. We leverage a frozen VLM as a temporal-semantic supervisor. By extracting its precise cross-modal attention distributions as soft-label ground truths, we optimize the Action Choreographer via a Kullback-Leibler (KL) divergence loss, ensuring highly efficient convergence and accurate spatiotemporal grounding. Details of the  Layer-adaptive Action Choreographer and this distillation paradigm are elaborated in Sec.~\ref{subsec:alignment} and Sec.~\ref{subsec:distillation}, respectively.

\subsection{Layer-adaptive Action Choreographer}
\label{subsec:alignment}

To thoroughly eradicate temporal attention leakage and address the semantic entanglement highlighted in Sec.~\ref{sec:intro}, we introduce the Layer-adaptive Action Choreographer. This module is embedded within the action attention mechanism, which operates in parallel with the appearance attention block. It explicitly regulates the temporal execution of multiple actions through a dynamically computed temporal-action alignment map.

\subsubsection{Global Temporal and Action Ordinal Tables}
To construct a deterministic mapping between physical video time and the logical action sequence, we define two globally shared, learnable embedding tables across all DiT blocks: i) Global Temporal Table \( \mathcal{T}_{tem} \in \mathbb{R}^{F_{max} \times D} \) that encodes the physical frame indices. For a video latent with \( F \) frames, we extract \( P_{tem} = \mathcal{T}_{tem}(t_{idx}) \in \mathbb{R}^{F \times D} \), where \( t_{idx} \in \{0, 1, \dots, F-1\} \).
ii) Action Ordinal Table \( \mathcal{T}_{act} \in \mathbb{R}^{L_{max} \times D} \) that encodes the sequence order of the valid action tokens. Supposing the parsed action prompt \( z_{act} \) contains \( N \) valid tokens, we obtain \( P_{act} = \mathcal{T}_{act}(n_{idx}) \in \mathbb{R}^{N \times D} \), where \( n_{idx} \in \{0, 1, \dots, N-1\} \).

A naive approach to temporal-action alignment would be directly optimizing a static layer-wise map parameter \( \mathbf{M} \in \mathbb{R}^{F \times N} \). However, we deliberately abandon this in favor of our global tables coupled with lightweight MLPs. The motivations are twofold: i) Flexibility for Variable Lengths: The number of valid action tokens (\(N\)) dynamically fluctuates across different user prompts. A static map with fixed dimensions inherently fails to accommodate variable-length instructions seamlessly. ii) Generalization: A static bias map acts as a mere lookup table, essentially memorizing dataset biases (\eg, blindly memorizing that ``the 10-th frame typically corresponds to the 1st action''). It lacks a fundamental understanding of continuous time and sequential progression. In contrast, by learning the topological mappings of \( P_{tem} \) and \( P_{act} \) through an MLP, the model captures the generalized relative rules, \eg \textit{``as the action ordinal increases, its corresponding temporal activation peak should smoothly shift backward.''} Armed with this inductive bias, even if the model is primarily trained on sequences of two actions, it can effortlessly generalize to execute more actions during inference, adaptively distributing temporal attention without catastrophic failure.

\subsubsection{Layer-adaptive Temporal-Action Alignment Map}
Within the \(l\)-th DiT block, we first spatially expand the temporal canvas \(P_{tem}\) to match the spatial resolution of the visual tokens. Since all spatial pixels \( (h, w) \) within the same frame \( t \) share identical temporal characteristics, \(P_{tem}\) is broadcasted to \( P_{t\_expand} \in \mathbb{R}^{(F \times H \times W) \times D} \). 

Subsequently, a layer-specific lightweight \(\text{MLP}^{(l)}\) computes the matching score between every visual spatial-temporal coordinate and every action ordinal token, yielding the precise alignment map \( M^{(l)} \):
\begin{equation}
    M^{(l)} = \text{MLP}^{(l)} \left( P_{t\_expand}, P_{act} \right) \in \mathbb{R}^{(F \times H \times W) \times N}.
\end{equation}
Crucially, \( M^{(l)}_{i, j} \) mathematically signifies the explicit degree of attention that the \(i\)-th visual token (spanning time and space) is compelled to allocate to the \(j\)-th semantic action token.

To integrate this choreographed bias into the cross-attention calculation, we compute the standard attention logits between the visual queries \( Q_{act} \) and the action text keys \( K_{act} \). 
%
%
The final modulated attention scores are formulated as:
\begin{equation}
    \mathbf{S}_{final} = \frac{Q_{act}K_{act}^\top}{\sqrt{d}} + M^{(l)},
\end{equation}
where \( d \) is the dimension of the attention head. Finally, the Softmax activation is applied to aggregate the value features \( V_{act} \):
\begin{equation}
    \text{ActionAttn}_{out} = \text{Softmax}(\mathbf{S}_{final}) \cdot V_{act}.
\end{equation}
Through this deterministic addition, the Action Choreographer acts as a rigid mask. It alleviates the temporal leakage issue by forcing the attention mechanism to drop visually salient but temporally irrelevant tokens, guaranteeing that the multi-action prompt is executed accurately over the physical video timeline.

\subsection{Temporal-Action Alignment Distillation}
\label{subsec:distillation}

While the Layer-adaptive Action Choreographer provides a rigorous structure to mitigate temporal leakage, optimizing the dynamic bias map $M^{(l)}$ from scratch solely via the standard diffusion loss $\mathcal{L}_{FM}$ is notoriously unstable, trapping itself in suboptimal local minima without learning the precise time-to-action correspondences. To alleviate this, we propose the Temporal-Action Alignment Distillation paradigm. We capitalize on the profound temporal grounding capabilities of pre-trained VLMs~\cite{qwen3vl}, repurposing them as temporal-semantic supervisors to provide soft-label ground truths for our choreographer.

\subsubsection{Hierarchical Extraction Mechanism}
To extract the localization prior, we concatenate a task-specific meta-prompt (\textit{``Describe the temporal sequence of actions in the video''}) with the parsed $p_{act}$ as a unified text input to a frozen VLM. During a single forward pass over the corresponding video, the VLM computes a complete causal attention matrix across all layers and heads. Let $\mathbf{A} \in \mathbb{R}^{L \times H \times N_{all} \times N_{all}}$ denote the raw attention weights. We specifically slice the cross-attention matrix $\mathbf{A}_{cross} \in \mathbb{R}^{L \times H \times N \times M}$ that captures the interaction between the target action tokens (indexed by $\mathcal{I}_{act}$, size $N$) and the visual video tokens (indexed by $\mathcal{I}_{vid}$, size $M = F_v \times H_v \times W_v$).

Modern VLMs consist of dozens of layers and heads, many of which are responsible for internal text-text syntactic reasoning rather than vision-language alignment. To automatically identify the optimal parts that genuinely bridges the temporal semantics, we design a hierarchical extraction mechanism based on two physically-motivated criteria:

\textbf{i) Layer-level Cross-Modal Engagement:} 
If a layer allocates the vast majority of its attention weights to the video tokens rather than preceding text context or punctuation, it signifies that this layer is specialized in cross-modal feature fetching. We calculate the average video attention ratio for each layer and head:
\begin{equation}
    \mathcal{R}_{layer, head} = \frac{1}{N} \sum_{i=1}^{N} \sum_{j=1}^{M} \mathbf{A}_{cross}[layer, head, i, j].
\end{equation}
We filter out candidate layers where $\mathcal{R}$ falls below a threshold, ensuring the selected layers are actively observing the video.

\textbf{ii) Head-level Temporal Sharpness:} 
Among the cross-modal layers, an excellent alignment head should not uniformly average all video frames, which equates to global average pooling. Instead, it should act as a spotlight, precisely focusing on the specific spatiotemporal patches where an action unfolds. We quantify this property using information entropy. We first normalize the attention over the video dimension to form a valid distribution $\hat{\mathbf{A}}$:
\begin{equation}
    \hat{\mathbf{A}}[i, j] = \frac{\mathbf{A}_{cross}[i, j]}{\sum_{k=1}^{M} \mathbf{A}_{cross}[i, k] + \epsilon},
\end{equation}
where $\epsilon$ is a small scalar for numerical stability. The entropy $H$ and the subsequent sharpness score $\mathcal{S}_{sharp}$ are defined as:
\begin{equation}
    H_{head, i} = - \sum_{j=1}^{M} \hat{\mathbf{A}}[i, j] \log (\hat{\mathbf{A}}[i, j] + \epsilon), \quad \mathcal{S}_{sharp} = \frac{1}{N} \sum_{i=1}^{N} \left( \frac{1}{H_{head, i} + \epsilon} \right).
\end{equation}
The heads that maximize $\mathcal{S}_{sharp}$ within the high-$\mathcal{R}_{video}$ layers are selected as the optimal heads. Their average attention map is transposed and adopted as the target map $\mathbf{M}^{GT} \in \mathbb{R}^{M \times N}$.

\subsubsection{Distribution Distillation via KL Divergence}
With the optimal map $\mathbf{M}^{GT}$ obtained, we formulate the distillation process as a probability distribution matching task. Let $M^{(l)}$ be the alignment map predicted by our LAC. We convert $M^{(l)}$ into a log-probability space along the action token dimension, yielding $\log \mathbf{P}^{(l)} = \text{LogSoftmax}(M^{(l)})$. 

Simultaneously, we ensure the target $\mathbf{M}^{GT}$ is strictly normalized into a valid probability distribution $\mathbf{Q}$ over the action dimension to prevent numerical instability caused by zero-regions:
\begin{equation}
    \mathbf{Q}[j, i] = \frac{\mathbf{M}^{GT}[j, i]}{\sum_{k=1}^{N} \mathbf{M}^{GT}[j, k] + \epsilon}.
\end{equation}
Finally, we penalize the discrepancy between the student's temporal-action alignment and the VLM's prior using the KL divergence loss:
\begin{equation}
    \mathcal{L}_{align} = \frac{1}{M} \sum_{j=1}^{M} \mathcal{D}_{KL}(\mathbf{Q}_j \parallel \mathbf{P}^{(l)}_j).
\end{equation}
During training, this distillation loss is optimized jointly with the main diffusion objective: $\mathcal{L}_{total} = \mathcal{L}_{FM} + \lambda \mathcal{L}_{align}$, where $\lambda$ is a balancing coefficient. This white-box distillation strategy elegantly injects dense temporal grounding priors into the DiT, ensuring rapid convergence and exceptional multi-action sequential control.

\section{Experiments}
\subsection{Datasets and Evaluation Metrics}
We used the HumanVid~\cite{wang2024humanvid} and TASTE-Rob~\cite{zhao2025taste} datasets for model training and comparison, which contain a large number of videos with multi-action execution.
For the evaluation metrics, Following previous work, we adopt Fréchet Video Distance (FVD)~\cite{unterthiner2019fvd} and CLIP similarity (CLIPSIM)~\cite{clip} to measure the model's performance.
Besides, we follow the StoryEval benchmark~\cite{wang2025your} to evaluate the action completion rate in the generated video.
Furthermore, we utilize VBench~\cite{huang2024vbench} to conduct a more comprehensive assessment of model performance across multiple dimensions, including subject consistency, motion smoothness, motion dynamics, and visual quality.

\subsection{Comparison with Existing Methods}
We adopt Wan2.1~\cite{wan2025wan} as the backbone, and  more implementation details are provided in Sec.~\ref{sec:Implementation details} of the appendix. 
We first compare our method with existing video diffusion models on the action generation task, including ModelScope~\cite{wang2023modelscope}, VideoCrafter2~\cite{chen2024videocrafter2}, LaVie~\cite{wang2024lavie}, CogVideoX~\cite{yang2024cogvideox}, HunyuanVideo~\cite{kong2024hunyuanvideo}, and Wan2.2~\cite{wan2025wan}. We also conduct a user study for more comprehensive comparison, and details are provided in Sec.~\ref{sec:us}.
We also compare our method on the image-to-video generation task. The detailed results and analysis are in Sec.~\ref{sec:predict}  of the appendix.

\begin{table}[t]
  \small
  \renewcommand\arraystretch{1.1}
  \centering
  \caption{Quantitative comparison with existing methods on the action generation task. Lower FVD values indicate better performance, whereas higher values on the other metrics correspond to better results. \textbf{Bold} represents the best performance, and \underline{underline} represents the second-best.}
  \vspace{2mm}
  \label{table:cmp}
  \scalebox{0.96}{
    \begin{tabular}{lccccccc}
      \toprule
      Method & FVD & CLIPSIM & \makecell{Completion \\ Rate} & \makecell{Subject\\Consistency} & \makecell{Motion\\Smoothness} & \makecell{Dynamic\\Degree} & \makecell{Imaging\\Quality} \\
      \midrule
      ModelScope & 1088.87 & 0.2842 & 0.3056 & 94.67 & 96.91 & 44.33 & 62.16 \\
      VideoCrafter2 & 874.87 & 0.2820 & 0.3080 & 94.84 & 98.70 & 15.34 & 64.51 \\
      LaVie   & 653.76 & 0.2816 & 0.2508 & 95.10 & 98.85 & 11.01 & 66.48 \\
      CogVideoX  & 603.89 & 0.2779 & 0.4710 & 95.35 & 97.44 & 49.13 & \underline{68.76} \\
      HunyuanVideo & 577.69 & \underline{0.2952} & 0.5134 & 95.30 & \underline{98.27} & 53.66 & 68.45 \\
      Wan 2.2 & \underline{539.42} & 0.2925 & \underline{0.5237} & \textbf{96.09} & 98.20 & \underline{54.00} & 68.44 \\
      
      Ours  & \textbf{515.05} & \textbf{0.2977} & \textbf{0.6358} & \underline{95.53} & \textbf{98.91} & \textbf{70.33} & \textbf{69.87} \\
      \bottomrule
    \end{tabular}
  }
\end{table}

\begin{table}[t]
  \small
  \renewcommand\arraystretch{1.1}
  \centering
  \caption{Quantitative comparison with existing methods on the image-to-video generation task. Lower FVD values indicate better performance, whereas higher values on the other metrics correspond to better results. \textbf{Bold} represents the best performance, and \underline{underline} represents the second-best.}
  \vspace{2mm}
  \label{table:cmp_predict}
  \scalebox{0.96}{
    \begin{tabular}{lccccccc}
      \toprule
      Method & FVD & CLIPSIM & \makecell{Completion \\ Rate} & \makecell{Subject\\Consistency} & \makecell{Motion\\Smoothness} & \makecell{Dynamic\\Degree} & \makecell{Imaging\\Quality} \\
      \midrule

      CogVideoX  & 574.41 & 0.2878 & 0.4936 & 93.15 & 96.32 & 50.01 & \underline{66.09} \\
      
      HunyuanVideo & 344.67 & 0.2926 & 0.5793 & \underline{93.59} & 97.68 & \underline{55.27} & 65.73 \\
      
      Wan 2.2 & \underline{317.26} & \underline{0.2933} & \underline{0.5875} & \textbf{94.78} & \underline{98.35} & 53.01 & 65.92 \\
      
      Ours  & \textbf{238.03} & \textbf{0.2959} & \textbf{0.6793} & 93.43 & \textbf{98.89} & \textbf{56.67} & \textbf{66.69} \\
      
      \bottomrule
    \end{tabular}
  }
\end{table}

\begin{figure*}[ht]
\centering
    \includegraphics[width=\textwidth]{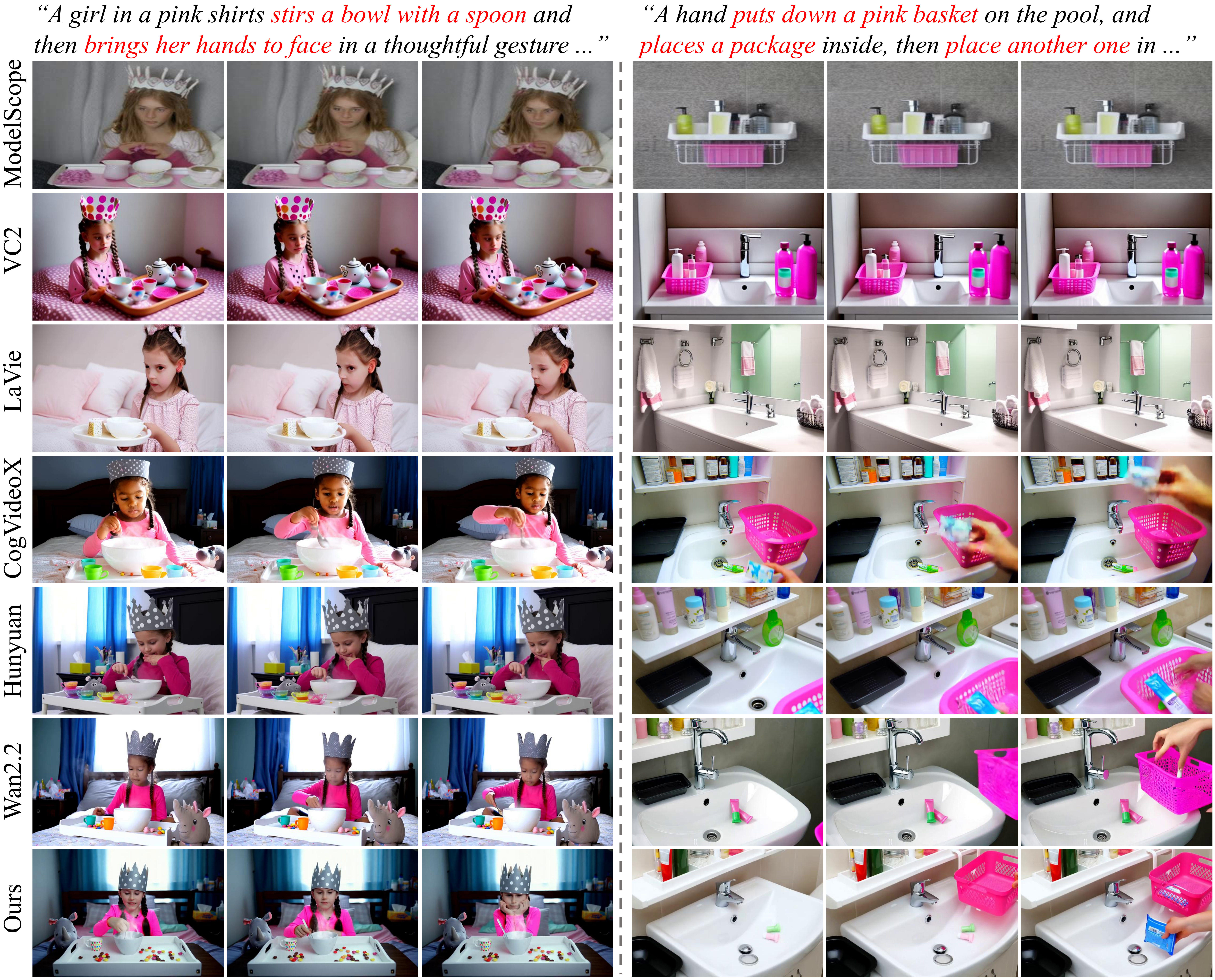}
    \caption{Visual comparison on the action generation task. For clarity, VideoCrafter2~\cite{chen2024videocrafter2} is represented as VC2. CogvideoX~\cite{yang2024cogvideox} uses version 5B, Wan 2.2~\cite{wan2025wan} uses version A14B.
    }
    \label{fig:cmp}
\end{figure*}

\noindent \textbf{Quantitative Comparison.} 
Quantitative comparisons with existing methods on action generation task are shown in~\cref{table:cmp}. Compared with previous models, our method achieves excellent performance in various metrics, especially in terms of completion rate.

\noindent \textbf{Qualitative Comparison.} 
Visual comparisons are presented in Fig.~\ref{fig:cmp}.
It can be observed that existing methods often lose certain actions in the action sequence instructions, such as "place another one in the pool". In contrast, our method can perform multi-action generation better.

\section{Comparison on Image-to-Video Generation Task} \label{sec:predict}

We compared our approach with existing methods on the image-to-video generation task. Specifically, given the current observation (in image form) and the future action sequence instructions, the model predicts the visual outcome of the future action. The results, shown in Tab.~\ref{table:cmp_predict}, demonstrate the superiority of our method.

\subsection{Ablation Study}
\noindent \textbf{Effect of the Layer-adaptive Action Choreographer.} 
The analysis of the Layer-adaptive Action Choreographer's performance is shown in Tab.~\ref{table: ab lac}. The first row represents the process of removing the alignment map generation, and the second row represents directly setting a learnable static $M^{(l)}$. As mentioned earlier, the static $M^{(l)}$ fails to accommodate variable-length instructions seamlessly, resulting in minimal performance gain. In contrast, our approach is the most effective.

\noindent \textbf{Effect of the Temporal-Action Alignment Distillation.} 
The analysis of the component's performance is shown in Tab.~\ref{table: ab distill}. The first row represents the result after removing the alignment distillation process, and the second row represents the result after directly using the average of the attention maps from all layers as $\mathbf{M}^{GT}$. The results demonstrate the effectiveness of the proposed alignment distillation and hierarchical extraction mechanism.

\noindent \textbf{More Analysis for other Components.} We further analyze other components, including the role of the dual-stream decoupling attention mechanism in Tab.~\ref{table: ab decouple} and the selection of the alignment constraint form in Tab.~\ref{table: ab kl}. Due to page limitations, we conducted a detailed analysis in Sec.~\ref{sec:more ab}.

\begin{figure}[t]
\centering
\small

\begin{minipage}[t]{0.50\linewidth}
    \centering
    \captionof{table}{Effect of the Action Choreographer.}
    \label{table: ab lac}
    \begin{tabular}{ccc}
      \toprule
      How to Obtain Alignment Map & FVD & Rate \\
      \midrule
      \ding{56} & 532.14 & 0.5358  \\
      Static Alignment Map & 530.26 & 0.5679 \\
      Ours  & \textbf{515.05} & \textbf{0.6358} \\
      \bottomrule
    \end{tabular}
\end{minipage}
\hspace{6mm}
\begin{minipage}[t]{0.4\linewidth}
    \centering
    \captionof{table}{Effect of alignment distillation.}
    \label{table: ab distill}
    \begin{tabular}{ccc}
      \toprule
      Distillation Forms & FVD & Rate \\
      \midrule
      \ding{56} & 531.26 & 0.5513  \\
      Using Average Map & 530.45 & 0.5597 \\
      Ours  & \textbf{515.05} & \textbf{0.6358} \\
      \bottomrule
    \end{tabular}
\end{minipage}

\vspace{4mm}

\begin{minipage}[t]{0.50\linewidth}
    \centering
    \captionof{table}{Analysis for the decoupling framework }
    \label{table: ab decouple}
    \begin{tabular}{ccc}
      \toprule
      Appearance-Action Decoupling & FVD & Rate \\
      \midrule
      \ding{56} & 530.28 & 0.5519  \\
      Ours  & \textbf{515.05} & \textbf{0.6358} \\
      \bottomrule
    \end{tabular}
\end{minipage}
\hspace{6mm}
\begin{minipage}[t]{0.4\linewidth}
    \centering
    \captionof{table}{Analysis for the $\mathcal{L}_{align}$'s  Form}
    \label{table: ab kl}
    \begin{tabular}{ccc}
      \toprule
      Different Forms & FVD & Rate \\
      \midrule
      MSE & 529.34 & 0.5962  \\
      Ours  & \textbf{515.05} & \textbf{0.6358} \\
      \bottomrule
    \end{tabular}
\end{minipage}


\end{figure}

\section{Conclusion and Future Work}
We propose SAX, a novel diffusion transformer framework designed to synergistically generate appearance and dynamic motion for complex video generation and prediction. To address the critical bottlenecks of semantic entanglement and temporal attention leakage, we introduce a dual-stream attention mechanism that explicitly decouples dynamic action interactions from static appearance synthesis. To further establish precise temporal-action mappings, we design a layer-adaptive action orchestrator that integrates a shared global Temporal Table and an action Ordinal Table to dynamically generate layer-wise temporal-action alignment maps. Additionally, to overcome the implicit convergence challenges inherent in optimizing these alignments, we inject the robust temporal-action grounding priors of VLM into the learning process via distribution distillation. 
While SAX significantly advances the capability of video diffusion models in multi-action execution, we acknowledge a few conservative limitations. Our current framework is primarily tailored for chronological sequential actions. Handling dense, simultaneously overlapping actions with complex spatial interactions remains an open challenge for future spatiotemporal decoupling research.

\section*{Acknowledgements}
This work was supported in part by National Science and Technology Major Project 2025ZD1601300, in part by Grant 2023-JCJQ-LA-001-088, in part by New Generation Artificial Intelligence-National Science and Technology Major Project 2026ZD0128001, in part by the Natural Science Foundation of China under Grant 62625202.

\bibliography{egbib}

\clearpage
\section*{NeurIPS Paper Checklist}

\begin{enumerate}

\item {\bf Claims}
    \item[] Question: Do the main claims made in the abstract and introduction accurately reflect the paper's contributions and scope?
    \item[] Answer: \answerYes{} 
    \item[] Justification: reflect these.

\item {\bf Limitations}
    \item[] Question: Does the paper discuss the limitations of the work performed by the authors?
    \item[] Answer: \answerYes{} 
    \item[] Justification: we provide this in appendix.

\item {\bf Theory assumptions and proofs}
    \item[] Question: For each theoretical result, does the paper provide the full set of assumptions and a complete (and correct) proof?
    \item[] Answer: \answerNA{} 
    \item[] Justification: No theoretical result.

    \item {\bf Experimental result reproducibility}
    \item[] Question: Does the paper fully disclose all the information needed to reproduce the main experimental results of the paper to the extent that it affects the main claims and/or conclusions of the paper (regardless of whether the code and data are provided or not)?
    \item[] Answer: \answerYes{} 
    \item[] Justification: we provide it in appendix.

\item {\bf Open access to data and code}
    \item[] Question: Does the paper provide open access to the data and code, with sufficient instructions to faithfully reproduce the main experimental results, as described in supplemental material?
    \item[] Answer: \answerNo{} 
    \item[] Justification: The code will be released after it has been organized.

\item {\bf Experimental setting/details}
    \item[] Question: Does the paper specify all the training and test details (e.g., data splits, hyperparameters, how they were chosen, type of optimizer) necessary to understand the results?
    \item[] Answer: \answerYes{} 
    \item[] Justification: we provide it in appendix.

\item {\bf Experiment statistical significance}
    \item[] Question: Does the paper report error bars suitably and correctly defined or other appropriate information about the statistical significance of the experiments?
    \item[] Answer: \answerNA{} 
    \item[] Justification: not suitable for this work.

\item {\bf Experiments compute resources}
    \item[] Question: For each experiment, does the paper provide sufficient information on the computer resources (type of compute workers, memory, time of execution) needed to reproduce the experiments?
    \item[] Answer: \answerYes{} 
    \item[] Justification: we provide it in appendix.
    
\item {\bf Code of ethics}
    \item[] Question: Does the research conducted in the paper conform, in every respect, with the NeurIPS Code of Ethics \url{https://neurips.cc/public/EthicsGuidelines}?
    \item[] Answer: \answerYes{} 
    \item[] Justification: the research conducted in the paper conform, in every respect.

\item {\bf Broader impacts}
    \item[] Question: Does the paper discuss both potential positive societal impacts and negative societal impacts of the work performed?
    \item[] Answer: \answerYes{} 
    \item[] Justification: we provide it in appendix.
    
\item {\bf Safeguards}
    \item[] Question: Does the paper describe safeguards that have been put in place for responsible release of data or models that have a high risk for misuse (e.g., pre-trained language models, image generators, or scraped datasets)?
    \item[] Answer: \answerNA{} 
    \item[] Justification: no risk.

\item {\bf Licenses for existing assets}
    \item[] Question: Are the creators or original owners of assets (e.g., code, data, models), used in the paper, properly credited and are the license and terms of use explicitly mentioned and properly respected?
    \item[] Answer: \answerYes{} 
    \item[] Justification: meets requirements.

\item {\bf New assets}
    \item[] Question: Are new assets introduced in the paper well documented and is the documentation provided alongside the assets?
    \item[] Answer: \answerNA{} 
    \item[] Justification: no assets.

\item {\bf Crowdsourcing and research with human subjects}
    \item[] Question: For crowdsourcing experiments and research with human subjects, does the paper include the full text of instructions given to participants and screenshots, if applicable, as well as details about compensation (if any)? 
    \item[] Answer: \answerYes{} 
    \item[] Justification: we provide it.

\item {\bf Institutional review board (IRB) approvals or equivalent for research with human subjects}
    \item[] Question: Does the paper describe potential risks incurred by study participants, whether such risks were disclosed to the subjects, and whether Institutional Review Board (IRB) approvals (or an equivalent approval/review based on the requirements of your country or institution) were obtained?
    \item[] Answer: \answerNA{} 
    \item[] Justification: no risk.

\item {\bf Declaration of LLM usage}
    \item[] Question: Does the paper describe the usage of LLMs if it is an important, original, or non-standard component of the core methods in this research? Note that if the LLM is used only for writing, editing, or formatting purposes and does \emph{not} impact the core methodology, scientific rigor, or originality of the research, declaration is not required.
    \item[] Answer: \answerYes{} 
    \item[] Justification: we provide it in appendix.

\end{enumerate}

\clearpage


\appendix

\section*{Appendix}



\section{More Visual Results} \label{sec:more vis}

Given the inherent limitations of static frames in depicting continuous sequential dynamics, we highly encourage readers to view the supplementary video (video.mp4). This video provides comprehensive side-by-side comparisons that vividly illustrate the dynamic superiority of our SAX framework. It intuitively demonstrates how our method smoothly executes complex multi-action instructions in strict chronological order, while effectively alleviate the severe action omission and state freezing issues prevalent in current baseline models. 
We also demonstrate the action generation results in the robotic scene in video.mp4.

\section{User study} \label{sec:us}
To enable a more comprehensive evaluation, we further conduct a human preference study on the generated videos from different methods. For each text prompt, participants are presented with video samples generated by multiple models and asked to select the most preferred result according to two evaluation criteria: \textit{Action Quality} and \textit{Appearance Quality}. We then compute the preference rate of each method, defined as the proportion of times it is selected as the best-performing result. As shown in Tab.~\ref{table: new user study with vdm}, our method achieves the highest preference scores on both Action Quality and Appearance Quality, demonstrating its superior capability in generating realistic appearances while accurately executing complex multi-action sequences.

\section{More Analysis for other Components} \label{sec:more ab}

\subsection{Analysis for the Dual-Stream Decoupling Framework}
Tab.~\ref{table: ab decouple} presents an ablation study on the proposed Dual-Stream Decoupling mechanism. The first row corresponds to the baseline configuration, where the original global cross-attention is directly applied without disentangling appearance and motion representations. As discussed in our motivation, existing diffusion-based video generation and prediction models often suffer from semantic entanglement between static appearance attributes and dynamic motion concepts when handling complex multi-action prompts. Such entanglement causes the model to over-focus on dominant visual tokens, leading to action omission, temporal inconsistency, or motion freezing across long action sequences.

In contrast, our Dual-Stream Decoupling mechanism explicitly separates appearance synthesis from action interaction, enabling the model to independently model static visual identity and dynamic temporal evolution. This design effectively alleviates temporal attention leakage and improves the model’s ability to preserve coherent multi-action execution throughout the video. As shown in Table 1, introducing the proposed decoupled attention architecture consistently improves both motion-related and visual-quality metrics, demonstrating the effectiveness of our design in achieving accurate temporal-action alignment while maintaining high-fidelity appearance generation.

\subsection{Analysis for the Alignment Loss}
Tab.\ref{table: ab kl} provides a ablation study on the formulation of the alignment loss. The results demonstrate that the proposed Kullback-Leibler (KL) divergence-based formulation markedly outperforms the conventional Mean Squared Error (MSE) approach. The superiority of KL divergence stems from its ability to treat the map alignment as a distribution-matching problem rather than a point-wise regression task. Since the attention maps extracted from VLM represent a sparse probability distribution over temporal video tokens, the KL Divergence effectively captures the relative importance of action-relevant regions. Conversely, MSE fails to account for the logit-level dynamics of the cross-attention mechanism, often leading to vanishing gradients and blurred temporal boundaries when trying to fit the extremely small absolute values of attention weights.


      
      
      
      

\begin{table}[t]
  \small
  \renewcommand\arraystretch{1.1}
  \centering
  \caption{User study with existing video diffusion models.}
  \label{table: new user study with vdm}
  \setlength{\tabcolsep}{3.5pt}
    \begin{tabular}{lcc}
      \toprule
      Method & Action Quality ↑ & Appearance Quality ↑ \\
      \midrule
      ModelScope~\cite{wang2023modelscope} & 4.35\% & 1.83\% \\
      VC2~\cite{chen2024videocrafter2} & 6.64\% & 3.14\% \\
      LaVie~\cite{wang2024lavie} & 10.47\% & 11.29\% \\
      CogVideoX~\cite{yang2024cogvideox} & 12.27\% & 13.68\% \\
      Hunyuan~\cite{kong2024hunyuanvideo} & 14.92\% & 20.85\% \\
      Wan 2.2~\cite{wan2025wan} & 15.17\% & 22.46\% \\
      Ours & \textbf{36.18\%} & \textbf{26.75\%} \\
      \bottomrule
    \end{tabular}
\end{table}

\section{Comparison on COA Metric} \label{sec:coa}
We introduce the Chronological Order Accuracy (COA) to measure temporal ordering. Following StoryEval, for each generated video and its multi-action prompt, the VLM is queried to answer: i) Did all prompted actions occur. ii) Did they occur in the exact chronological order specified by the prompt, without temporal overlap. A video only scores a Pass if both conditions are strictly met; otherwise, it scores a Fail. The results are presented in the Table R1-1, which will be included in the revised manuscript. As shown in the table, when evaluated on strict chronological ordering, the performance of existing state-of-the-art models drops. In contrast, our SAX framework maintains a higher COA.

\begin{table}[t]
  \small
  \renewcommand\arraystretch{1.1}
  \centering
  \caption{Comparison with off-the-shelf baselines on COA metric. Wan2.1* indicates that Wan2.1 is finetuned on our used training sets.}
  \label{table: coa}
  \setlength{\tabcolsep}{3.5pt}
    \begin{tabular}{lc}
      \toprule
      Method & COA ↑ \\
      \midrule
      ModelScope~\cite{wang2023modelscope} & 0.3010 \\
      VC2~\cite{chen2024videocrafter2} & 0.3047 \\
      LaVie~\cite{wang2024lavie} & 0.2496 \\
      CogVideoX~\cite{yang2024cogvideox} & 0.4690 \\
      Hunyuan~\cite{kong2024hunyuanvideo} & 0.5094 \\
      Wan 2.2~\cite{wan2025wan} & 0.5108 \\
      Wan 2.1*~\cite{wan2025wan} & 0.5115 \\
      Ours & \textbf{0.6208} \\
      \bottomrule
    \end{tabular}
\end{table}

\section{Compare with Wan2.1 finetuned on the HumanVid and TASTE-Rob}
We conduct the exact experiment you requested, i.e., Wan2.1 finetuned on the HumanVid and TASTE-Rob datasets with ALL SAX components removed, represented as Wan2.1* . The Table R1-2 presents the disentangled comparison. Please note that the "most-ablated" model you mentioned in Table 2 still retains the Dual-Stream Decoupling mechanism, which contributed to its superiority over the off-the-shelf baseline.

As shown in the table, merely fine-tuning the Wan2.1 on the target datasets provides a marginal improvement. This validates our core motivation stated in the introduction: existing models suffer from semantic entanglement and temporal attention leakage. Simply exposing the model to more multi-action data does not overcome these structural bottlenecks. Moreover, by comparing the Wan2.1 fine-tuned baseline with our full SAX model, we prove that the performance improvement is mainly driven by our architectural designs.

\begin{table}[t]
  \small
  \renewcommand\arraystretch{1.1}
  \centering
  \caption{Comparison with Wan2.1 finetuned baseline.}
  \vspace{2mm}
  \label{table:wan21}
  \scalebox{0.96}{
    \begin{tabular}{lccccccc}
      \toprule
      Method & FVD & CLIPSIM & \makecell{Completion \\ Rate} & \makecell{Subject\\Consistency} & \makecell{Motion\\Smoothness} & \makecell{Dynamic\\Degree} & \makecell{Imaging\\Quality} \\
      \midrule
      
      Wan 2.1* & {536.80} & {0.2936} & {0.5242} & {95.44} & {98.23} & 60.17 & 69.38 \\
      
      Ours  & \textbf{515.05} & \textbf{0.2977} & \textbf{0.6358} & \textbf{95.53} & \textbf{98.91} & \textbf{70.33} & \textbf{69.87} \\
      
      \bottomrule
    \end{tabular}
  }
\end{table}

\section{Implementation Details} \label{sec:Implementation details}
We train the model for 10,000 iterations on 8 NVIDIA H20 GPUs with the total batch size of 32. The AdamW~\cite{adamw} optimizer is used with a learning rate of 1e-5. We set the loss weights $\lambda$ to 1e5, and set the threshold for $\mathcal{R}$ to 0.4.


\section{Societal Impacts} \label{sec:impact}

Potential Positive Impacts: Advancing controllable, multi-action video generation holds transformative potential for the creative industries. By lowering the barrier to translating complex text scripts into coherent visual narratives, SAX democratizes filmmaking, animation, and game design for independent creators. Furthermore, the ability to generate precise, sequential events can significantly benefit educational and instructional content creation, such as synthesizing step-by-step medical training procedures or DIY tutorials. 

Conversely, the enhanced capability to synthesize highly realistic and logically coherent action sequences raises potential risks of misuse. Malicious actors could exploit such technologies to fabricate deceptive events or sophisticated deepfakes, potentially exacerbating the spread of misinformation.

\section{Declaration of LLM usage} \label{sec:llm usage}
We use Qwen3-VL-32B as the alignment supervisor. Large Language Models (ChatGPT) were used solely to improve the clarity and fluency of the writing. They did not contribute to the research conception, experimental design, data analysis, or interpretation of results.


\end{document}